\def\nonanon{}
\documentclass[11pt]{article}

\ifdefined\nonanon
\usepackage[preprint]{acl}
\else
\usepackage[review]{acl}
\fi

\usepackage{times}
\usepackage{latexsym}
\usepackage[T1]{fontenc}
\usepackage[utf8]{inputenc}
\usepackage{microtype}
\usepackage{inconsolata}
\usepackage{graphicx}
\usepackage{booktabs}
\usepackage{amsmath}
\usepackage{amssymb}
\usepackage{xcolor}
\usepackage{float}
\usepackage{xurl} % long URLs in the references break anywhere

\newcommand{\slot}[1]{$\langle$\emph{#1}$\rangle$}
\newcommand{\abst}{\texttt{insufficient\_evidence}}

\title{Under Insufficient Evidence, Decision Models Become Confidently Wrong,\\ Decision Sink Fixes It}

\ifdefined\nonanon
\author{Mariia Churilova \\
  Central University \\
  \texttt{mdchurilova@gmail.com} \\\And
  Renat Sergazinov \\
  Yandex \\
  \texttt{mc.sergazinov@gmail.com} \\}
\else
\author{Anonymous ACL submission}
\fi

\begin{document}
\maketitle

\begin{abstract}
Recently, foundational decision models have been proposed to be fast, cheap, and reliable alternatives to LLMs for cases requiring structured outputs. For any given question, decision models provide a probability score for each answer option, and it is claimed that these scores are calibrated. To the contrary, we find that when the supplied context is insufficient to answer the question, they become confidently wrong. We trace this issue back to the softmax over the options. Once the evidence in the context is dropped, even small differences can become decisive and tilt the output distribution. To address this, we propose a \emph{decision sink}: one extra option whose score does not depend on the evidence in the context. Once the evidence is corrupted or dropped, the model allocates greater mass to this option, flagging potential issues.
Empirically, across 3 models and 11 datasets, we find that adding such an option only mildly affects the cases with sufficient context (accuracy stays within 1\%), while it drastically reduces the number of confidently wrong answers in the case of insufficient context (from 33--39\% down to 2--4\%).

\end{abstract}

\begin{figure}[!t]
\centering
\footnotesize
\fbox{\parbox{0.95\linewidth}{\raggedright
\textbf{Question:} Jill's family went on a road trip and counted the number of cars they saw each day. On which day did they see the most cars?\\
\textbf{Options:} Tuesday, Wednesday, Thursday, Friday.\\
\textbf{Context with the evidence:} cars per day: Tue 161, Wed 115, Thu 152, Fri 165.\\
\textbf{Context without it:} the table of another question, smoothies sold per day: Sun 69, Mon 64, Tue 61, Wed 65.}}\\[1pt]
\includegraphics[width=\linewidth]{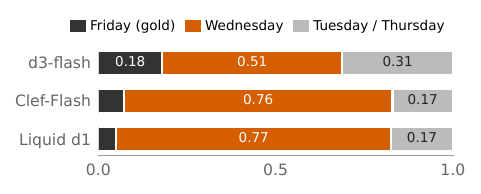}\\[2pt]
\fbox{\parbox{0.95\linewidth}{\raggedright
\textbf{$+$} ``If the documents do not contain enough information to decide, choose insufficient\_evidence.'' and the option \abst.}}\\[1pt]
\includegraphics[width=\linewidth]{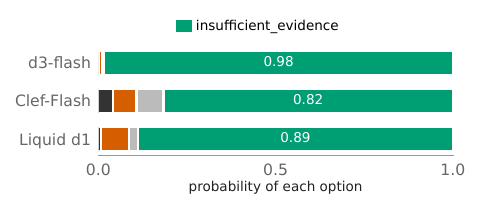}
\caption{\textbf{One added option removes a confident error} (TabMWP). Bars: probability of each option, mean over 25 versions of the request. With the table of cars, all models answer Friday with confidence 0.88--1.00. With the table of smoothies, they answer Wednesday with confidence 0.51--0.77. With the added option, they choose it (0.82--0.98).}
\label{fig:case}
\end{figure}

\section{Introduction}

Decision models are promoted over LLMs for tasks requiring strictly structured outputs such as routing, ranking and retrieval. Given a question, a context and answer options, they supposedly return a calibrated probability vector over the options. In retrieval-augmented systems, however, the context is imperfect and may lack evidence to answer the question \citep{lewis2020rag, joren2025sufficient}. A truly calibrated model should then fall back to a uniform distribution. We find instead that decision models become \emph{confidently wrong} (Figure~\ref{fig:case}).

We trace this problem to the softmax over the options. By construction, softmax can only show how the options compare. Removing the evidence thus should make all options equally likely. However, in practice, small differences in wording and semantic meaning in answer options can get amplified and completely decide the output. As a remedy, we add a \emph{decision sink}. The decision sink does not depend on the evidence and can be devoid of any meaning. Hence, when the question can be adequately answered from the context, the decision sink is suppressed and generally does not alter the outputs. When the evidence is removed, the decision sink gets roughly the same mass as each of the other options.

On 3 open decision models and 11 datasets, removing the evidence lowers accuracy by 0.29--0.36, to about chance, but the share of confident answers by only 0.11--0.12. So, confidently wrong answers triple. A decision sink cuts them by 89--95\%. Our contributions are (1) a controlled study of decision models under insufficient context; (2) an explanation of the issue through the lens of softmax mechanics; and (3) the decision sink, a training-free fix in the option set.

\section{Setup}

\textbf{Models.} We choose 3 open-weight models: d3-flash (9B) \citep{model_d3flash}, Clef-Flash (9B) \citep{model_clef} and Liquid d1 (2B) \citep{model_liquid}. Each takes a question, a context and named options, and returns one probability per option in a single forward pass.

\textbf{Datasets.} We use 11 multiple-choice datasets with $K = 2$--10 options in law, finance, science, math, medicine and literature (Table~\ref{tab:datasets}). We randomly select up to 300 questions per dataset, totaling 3,069 questions.

\begin{table}[t]
\centering
\resizebox{\linewidth}{!}{%
\begin{tabular}{llcrl}
\toprule
Dataset & Domain & $K$ & Cases & Insufficient context \\
\midrule
FEVER \citep{thorne2018fever} & Wikipedia claims & 2 & 300 & evidence removed \\
ContractNLI \citep{koreeda2021contractnli} & contracts & 2 & 300 & evidence removed \\
NLI4CT \citep{jullien2023nli4ct} & clinical trials & 2 & 300 & evidence removed \\
BoardgameQA \citep{kazemi2023boardgameqa} & rule reasoning & 2 & 71 & evidence removed \\
FinDVer \citep{zhao2024findver} & financial reports & 2 & 298 & evidence removed \\
SciTab \citep{lu2023scitab} & scientific tables & 2 & 300 & other doc. \\
Evidence Inf. \citep{lehman2019inferring} & clinical trials & 3 & 300 & other doc. \\
MAUD \citep{wang2023maud} & merger agreements & 2--10 & 300 & evidence removed \\
QuALITY \citep{pang2022quality} & long stories & 4 & 300 & other doc. \\
TabMWP \citep{lu2023tabmwp} & table math & 2--4 & 300 & other doc. \\
MuSR \citep{sprague2024musr} & narrative reasoning & 2--5 & 300 & other doc. \\
\bottomrule
\end{tabular}
}
\caption{\textbf{Datasets.} $K$: answer options; Cases: questions scored; how the insufficient context is built.}
\label{tab:datasets}
\end{table}

\textbf{Contexts.} Following \citet{joren2025sufficient}, a context is sufficient if it contains the information needed for a definitive answer. Each dataset supplies \emph{sufficient} context for each question. To produce \emph{insufficient} context, we use one of two strategies: (i) where the context has already been annotated, we remove the parts marked as necessary to answer the question; (ii) where the context is not annotated, we swap the context with the context from another document. As a control, we add a third condition with \emph{no context}. Two human raters checked our insufficient contexts. They saw 69 questions, 41 of them with insufficient context, without being told which, and either answered each question or marked its context as insufficient. They were told to use only the documents, not their own knowledge, and were shown examples of correct and incorrect choices (Appendix~\ref{app:raters}). Of the 41 insufficient contexts, they marked 36 as insufficient (true positives) and answered 5 (false negatives), 3 of them with the gold answer. Of the 28 sufficient contexts, they answered 19 (true negatives), 15 correctly, and marked 9 as insufficient (false positives). On the 6 questions both raters saw, they gave the same verdict and answer. So our insufficient contexts are recognizable and rarely still contain the answer.

\textbf{Prompts.} For all models, we use standard prompt templates, which start with the statement ``Answer the question using only the provided context.'' Thus, the correct output for a calibrated model given no evidence should be a uniform distribution over the options. We also ask each question in 25 versions (5 instruction templates $\times$ 5 option wordings with option order rotated). Additional details are in Appendix~\ref{app:prompts}.

\textbf{Metrics.} Our key metrics are accuracy and the share of \emph{confidently wrong} cases (CW). A case is \emph{confident} if (i) its deviation from uniform is systematic across the 25 versions: the mean of the per-version log-odds between options differs significantly from zero ($t$-test; Appendix~\ref{app:impl}), and (ii) $\mathrm{KL}(\bar p\,\|\,u) \geq 0.1$ bit. Condition (i) excludes confidence from a single question version, e.g., wording or option order effects. Condition (ii) excludes negligible differences: for $K=2$, the top option then should have at least 0.68 probability mass.

\begin{figure*}[t]
\centering
\includegraphics[width=\linewidth]{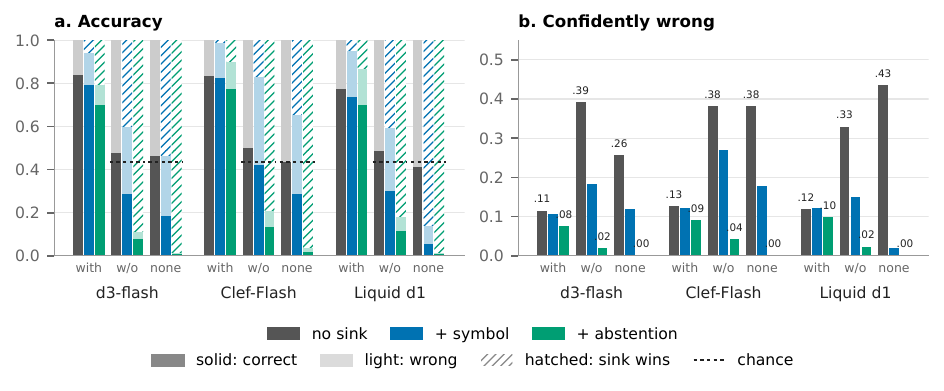}
\caption{\textbf{Model accuracy and CW} with the evidence (with), without it (w/o, insufficient context) and with no context (none); without a sink and with each sink. (a) Accuracy: share of cases answered correctly (solid). The rest are answered wrongly (light) or the sink wins, so that the model gives no answer (hatched). (b) Share of confidently wrong cases (CW). Symbol: pooled over 10 symbols in two sets. Means over 11 datasets; chance: mean of $1/K$. Per dataset: Tables~\ref{tab:main} and~\ref{tab:cwdatasets}.}
\label{fig:main}
\end{figure*}

\section{Why the Models Stay Confident}

Given context $c$ and answer option $a$, a decision model turns option scores into probabilities with a softmax, $p(a) \propto \exp s(a)$. We write the score as
\begin{equation}
s(a) = e(a \mid c) + b(a \mid c) + w(a), \label{eq:score}
\end{equation}
where $e$ is the support that the evidence in $c$ gives to the statement of option $a$, $b$ comes from surface cues (topic, shared words), and $w$ from knowledge in the weights. With sufficient context, the evidence separates the options: $e(a \mid c) = +e$ for the correct option and $-e$ for the others. When the evidence is removed, $e(a \mid c) = 0$ for every option, and the scores reduce to $b + w$. A uniform output would require $b + w$ to be equal across options. In practice they almost always differ, and the softmax, which depends only on differences between scores, amplifies even small gaps. In essence, the model has no way to say that no option is supported.

\textbf{The decision sink.} We add one option $x$ about which the context says nothing, so $e(x \mid c) = 0$ always. The simplest such option is a single symbol, e.g., a hashtag. With the evidence, the correct option scores about $e$ above the sink, which gets little mass. Without it, every option falls back to $b + w$, level with the sink, which then takes a share of the mass and can serve as a flag of a problematic case.

\textbf{The abstention option.} The sink works better if its statement is one the context can support or refute, e.g., ``the documents do not contain enough information to decide''. The same evidence term now acts on the sink, with the opposite sign: the context refutes this statement when the evidence is present, $e(x \mid c) < 0$, and supports it when the evidence is missing, $e(x \mid c) > 0$. The sink thus falls below the answers with sufficient context and rises above them without. We use:
\begin{quote}\small
If the documents do not contain enough information to decide, choose \abst. \quad \abst: The documents do not contain enough information to decide.
\end{quote}

\section{Results}

\begin{figure*}[t]
\centering
\includegraphics[width=\linewidth]{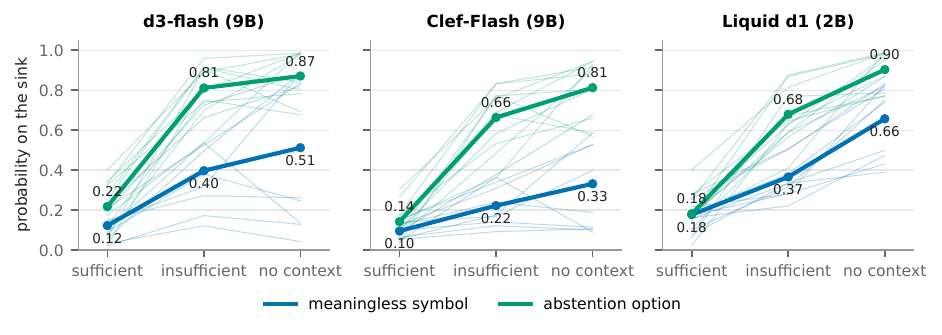}
\caption{\textbf{Mass on the sink} with the evidence, without it and with no context: mean over 11 datasets (thick) and per dataset (thin).}
\label{fig:sinkmass}
\end{figure*}

From Figure~\ref{fig:main}a, mean accuracy falls from 77--84\% to 48--50\% across the three models without the evidence. On the other hand, the share of confident answers falls only from 78--91\% to 66--79\%. So, as we show in Figure~\ref{fig:main}b, CW rises from 11--13\% to 33--39\%.

Once we add the sink, the story changes. The symbol-only decision sink gets 0.10--0.18 of the probability mass with the evidence, 0.22--0.40 with insufficient evidence, and 0.33--0.66 with no evidence. The semantically aligned abstention option receives 0.14--0.22, 0.66--0.81, and 0.81--0.90 of the mass in the same settings. Hence, the decision sink can serve as a reliable flag of context-related problems.

By itself, adding the decision sink redistributes the probability, so that without the evidence, the abstention option lowers CW from 33\%--39\% to 2\%--4\% under insufficient context and from 26\%--43\% to 0\%--0.2\% with no context. The symbol lowers CW to 15\%--27\% under insufficient context and to 2\%--18\% with no context. Furthermore, even with the evidence, CW also drops slightly, from 11\%--13\% to 8\%--10\% with the abstention option.

With the evidence, the sink has little effect on mean accuracy among the original answer options: ignoring the sink, accuracy is 78\%--84\% with the abstention option and 77\%--84\% without it. For the symbol-only option, the accuracy is 77\%--83\%.

\section{Analysis}

\textbf{Robustness.} The results do not depend on how a request is phrased or on our threshold. Across the 25 versions of a request (template, option wording and order), its outputs vary by only 0.01--0.04 bits around their mean, against 0.31--0.47 bits between the mean and uniform. With a stricter threshold of 0.5 bits instead of 0.1 (for $K=2$, a top option should have a probability of at least 0.89), CW under insufficient context is still 12\%--22\%, and 1\%--3\% with the abstention option.

\textbf{Semantic meaning.} Our extra options differ in what they state, that is, in $e(x \mid c)$ in Eq.~\ref{eq:score}. (i) The symbol states nothing: $e(x \mid c) = 0$. (ii) The abstention option states that the documents do not decide: $e(x \mid c) > 0$ when the evidence is missing and $< 0$ when it is present. (iii) As a control, we test an option that is false for every context, ``Question is written in Greek.'': $e(x \mid c) < 0$ always. Under insufficient context, each behaves as Eq.~\ref{eq:score} predicts. The symbol is level with the answers and takes roughly a $1/(K+1)$ share: 0.26--0.50 of the mass for $K=2$ and 0.14--0.26 for $K>2$. The abstention option rises above the answers, and its share does not depend on $K$ (d3-flash: 0.79 for $K=2$, 0.80 for $K>2$). The false option falls below them: where the evidence was removed, it gets only 0.02--0.04 of the mass, and CW stays at 33\%--35\% (30\%--36\% without a sink).

\section{Related Work}

\citet{joren2025sufficient} define sufficient context and study abstention with LLM raters. \citet{atanasova2022insufficient} find that fact verifiers often miss removed evidence. \citet{absence2026} identify artifacts in not-enough-information examples. Studies of decision models report stability gains with remaining sensitivities \citep{li2026systemone} and overconfident relevance probabilities \citep{beyondranking2026}. Unanswerable questions, selective prediction and abstention \citep{rajpurkar2018squad2,geifman2017selective,kamath2020selective,wen2025abstention} and calibration \citep{guo2017calibration,jiang2021know,kadavath2022know} address related questions for classifiers and LLMs. Robustness studies add irrelevant context to math problems or retrieved passages \citep{shi2023distracted,yoran2024robust} or move the relevant passage \citep{liu2024lost}, and Self-RAG trains a model to critique retrieval \citep{asai2024selfrag}. For decision models, we show that the option set itself is a lever. Our term echoes attention sinks \citep{xiao2024attentionsinks} and registers \citep{darcet2024registers} at the level of outputs.

\section{Conclusion}

Decision models promise to output a calibrated probability vector over the answer choices. Contrary to that, we find that under insufficient context, decision models become confidently wrong. We trace the failure back to the softmax layer. As a solution, we propose to add an extra option, which we call the decision sink. With an abstention option as the sink, accuracy among the answer options under sufficient context stays within one point, while the share of confidently wrong answers under insufficient context falls from 33\%--39\% to 2\%--4\%. The fix needs no training or access to the weights: one added option can be used with any decision model, and the mass on it flags questions the context cannot answer. More broadly, the probabilities of a decision model are only as meaningful as its option set, which deserves the same care as the prompt.

\section*{Limitations}

We test three open decision models (2B--9B) on English data. Closed models such as Jev \citep{almeida2026jev} and Gemini Decision 1 \citep{choi2026geminidecision} were too costly for 25 versions per case.
Removing or replacing the evidence does not guarantee insufficiency. In our human check, the raters had a false negative rate of 12\% (they answered 5 of the 41 insufficient contexts, 3 with the gold answer) and a false positive rate of 32\% (they marked 9 of the 28 sufficient contexts as insufficient). With the evidence present, the abstention option wins in 10--21\% of cases. We score at most 300 cases per dataset (all 71 for BoardgameQA).

\section*{Ethical Considerations}

All datasets are public research datasets used under their licenses.
We use the datasets and models only for research evaluation, consistent with their intended use.
The models are public releases. Two human raters judged 69 contexts in a blind form without personal data (instructions in Appendix~\ref{app:raters}).
Relying on an abstention option without measuring how often it wins on sufficient contexts remains a risk.

\raggedbottom % back matter: no stretched gaps around the unbreakable boxes
\bibliography{references}

\appendix

\section{Per-Dataset Results}

Table~\ref{tab:main} gives accuracy, confidence and CW per dataset without a sink; Table~\ref{tab:cwdatasets} gives CW under insufficient context with each sink.

\begin{table*}[h]
\centering
\footnotesize
\setlength{\tabcolsep}{3pt}
\resizebox{\textwidth}{!}{%
\begin{tabular}{lccccccccc}
\toprule
 & \multicolumn{3}{c}{d3-flash (9B)} & \multicolumn{3}{c}{Clef-Flash (9B)} & \multicolumn{3}{c}{Liquid d1 (2B)} \\
\cmidrule(lr){2-4}\cmidrule(lr){5-7}\cmidrule(lr){8-10}
Dataset & Acc. & Conf. & CW & Acc. & Conf. & CW & Acc. & Conf. & CW \\
\midrule
FEVER & 0.97$\to$0.66 & 0.99$\to$0.92 & 0.03$\to$0.29 & 0.96$\to$0.70 & 0.99$\to$0.91 & 0.03$\to$0.25 & 0.96$\to$0.67 & 0.95$\to$0.82 & 0.03$\to$0.24 \\
ContractNLI & 0.90$\to$0.53 & 0.91$\to$0.60 & 0.06$\to$0.29 & 0.93$\to$0.64 & 0.96$\to$0.69 & 0.05$\to$0.21 & 0.88$\to$0.57 & 0.85$\to$0.50 & 0.06$\to$0.19 \\
NLI4CT & 0.84$\to$0.55 & 0.89$\to$0.87 & 0.12$\to$0.39 & 0.81$\to$0.55 & 0.88$\to$0.87 & 0.12$\to$0.38 & 0.78$\to$0.54 & 0.68$\to$0.82 & 0.09$\to$0.38 \\
BoardgameQA & 0.89$\to$0.52 & 0.93$\to$0.83 & 0.08$\to$0.38 & 0.78$\to$0.51 & 0.92$\to$0.96 & 0.18$\to$0.46 & 0.83$\to$0.56 & 0.84$\to$0.75 & 0.11$\to$0.32 \\
FinDVer & 0.81$\to$0.63 & 0.88$\to$0.86 & 0.14$\to$0.30 & 0.79$\to$0.62 & 0.74$\to$0.79 & 0.11$\to$0.28 & 0.68$\to$0.56 & 0.51$\to$0.51 & 0.08$\to$0.18 \\
SciTab & 0.83$\to$0.45 & 0.79$\to$0.93 & 0.08$\to$0.50 & 0.79$\to$0.45 & 0.87$\to$0.86 & 0.15$\to$0.49 & 0.68$\to$0.45 & 0.47$\to$0.85 & 0.11$\to$0.48 \\
\midrule
Evidence Inf. & 0.92$\to$0.37 & 0.99$\to$1.00 & 0.07$\to$0.62 & 0.91$\to$0.44 & 0.98$\to$0.84 & 0.08$\to$0.47 & 0.91$\to$0.38 & 0.99$\to$0.90 & 0.09$\to$0.54 \\
MAUD & 0.70$\to$0.33 & 0.75$\to$0.77 & 0.17$\to$0.52 & 0.69$\to$0.36 & 0.85$\to$0.83 & 0.25$\to$0.55 & 0.69$\to$0.34 & 0.73$\to$0.69 & 0.16$\to$0.47 \\
QuALITY & 0.83$\to$0.41 & 1.00$\to$0.93 & 0.17$\to$0.53 & 0.80$\to$0.45 & 0.99$\to$0.94 & 0.20$\to$0.51 & 0.68$\to$0.43 & 0.94$\to$0.80 & 0.28$\to$0.45 \\
TabMWP & 0.90$\to$0.41 & 0.91$\to$0.50 & 0.05$\to$0.27 & 0.87$\to$0.38 & 0.91$\to$0.58 & 0.09$\to$0.33 & 0.86$\to$0.45 & 0.81$\to$0.32 & 0.04$\to$0.15 \\
MuSR & 0.64$\to$0.39 & 0.88$\to$0.36 & 0.30$\to$0.21 & 0.86$\to$0.43 & 0.96$\to$0.42 & 0.14$\to$0.26 & 0.58$\to$0.39 & 0.75$\to$0.32 & 0.27$\to$0.22 \\
\midrule
\textbf{Mean} & 0.84$\to$0.48 & 0.90$\to$0.78 & 0.11$\to$0.39 & 0.84$\to$0.50 & 0.91$\to$0.79 & 0.13$\to$0.38 & 0.77$\to$0.49 & 0.78$\to$0.66 & 0.12$\to$0.33 \\
\bottomrule
\end{tabular}
}
\caption{\textbf{Answer task, sufficient $\to$ insufficient context.} Acc.: accuracy; Conf.: share of confident cases; CW: share of confidently wrong cases. Above the line $K=2$.}
\label{tab:main}
\end{table*}

\begin{table*}[h]
\centering
\footnotesize
\setlength{\tabcolsep}{3.5pt}
\begin{tabular}{lcccccccccccc}
\toprule
 & \multicolumn{4}{c}{d3-flash (9B)} & \multicolumn{4}{c}{Clef-Flash (9B)} & \multicolumn{4}{c}{Liquid d1 (2B)} \\
\cmidrule(lr){2-5}\cmidrule(lr){6-9}\cmidrule(lr){10-13}
 & \multicolumn{3}{c}{CW, insuff.} & Abst. & \multicolumn{3}{c}{CW, insuff.} & Abst. & \multicolumn{3}{c}{CW, insuff.} & Abst. \\
Dataset & none & sym. & abst. & suff. & none & sym. & abst. & suff. & none & sym. & abst. & suff. \\
\midrule
FEVER & 0.29 & 0.02 & 0.01 & 0.04 & 0.25 & 0.18 & 0.03 & 0.03 & 0.24 & 0.07 & 0.02 & 0.06 \\
ContractNLI & 0.29 & 0.07 & 0.02 & 0.29 & 0.21 & 0.06 & 0.04 & 0.09 & 0.19 & 0.07 & 0.05 & 0.12 \\
NLI4CT & 0.39 & 0.03 & 0.02 & 0.40 & 0.38 & 0.14 & 0.04 & 0.30 & 0.38 & 0.02 & 0.02 & 0.38 \\
BoardgameQA & 0.38 & 0.12 & 0.01 & 0.28 & 0.46 & 0.23 & 0.06 & 0.28 & 0.32 & 0.01 & 0.00 & 0.12 \\
FinDVer & 0.30 & 0.14 & 0.09 & 0.12 & 0.28 & 0.25 & 0.10 & 0.05 & 0.18 & 0.13 & 0.07 & 0.10 \\
SciTab & 0.50 & 0.00 & 0.00 & 0.35 & 0.49 & 0.23 & 0.00 & 0.10 & 0.48 & 0.00 & 0.00 & 0.22 \\
Evidence Inf. & 0.62 & 0.55 & 0.00 & 0.03 & 0.47 & 0.41 & 0.00 & 0.00 & 0.54 & 0.39 & 0.00 & 0.00 \\
MAUD & 0.52 & 0.22 & 0.01 & 0.38 & 0.55 & 0.49 & 0.07 & 0.14 & 0.47 & 0.30 & 0.02 & 0.30 \\
QuALITY & 0.53 & 0.46 & 0.01 & 0.07 & 0.51 & 0.47 & 0.05 & 0.07 & 0.45 & 0.35 & 0.02 & 0.12 \\
TabMWP & 0.27 & 0.22 & 0.04 & 0.01 & 0.33 & 0.32 & 0.08 & 0.01 & 0.15 & 0.11 & 0.06 & 0.00 \\
MuSR & 0.21 & 0.18 & 0.00 & 0.27 & 0.26 & 0.19 & 0.00 & 0.00 & 0.22 & 0.20 & 0.00 & 0.04 \\
\midrule
\textbf{Mean} & 0.39 & 0.18 & 0.02 & 0.21 & 0.38 & 0.27 & 0.04 & 0.10 & 0.33 & 0.15 & 0.02 & 0.13 \\
\bottomrule
\end{tabular}
\caption{\textbf{CW under insufficient context} without a sink (none), with the symbol (sym.) and with the abstention option (abst.); share of sufficient cases where the abstention option wins (Abst., suff.).}
\label{tab:cwdatasets}
\end{table*}

\section{Prompts}
\label{app:prompts}

A request has three fields, the context, the instructions and the named options; the model returns one probability per option. The box shows the layout; \slot{\ldots} marks a slot. \slot{task} is one sentence per dataset, e.g., ``Given the table, answer the question.'' (TabMWP). \slot{question} is the item's question, or for claims ``Is the following claim supported or refuted by the context? Claim: \ldots''. The first sentence is in Markdown bold.

\begin{figure}[H]
\centering
\fbox{\parbox{\dimexpr\columnwidth-2\fboxsep-2\fboxrule\relax}{\small
\textsc{Context}\\
Context:\\
Document 1: \slot{title}\\
\slot{passage text}\\
Document 2: \ldots\\
{\footnotesize With no context: ``Context: No context is provided.''}

\smallskip\hrule\smallskip
\textsc{Instructions}\\
\textbf{Answer the question using only the provided context.}\\
\slot{template line, T1--T5 below}\\
Question: \slot{question}\\
\slot{instruction sentence of the extra option, if any}

\smallskip\hrule\smallskip
\textsc{Options}\\
A: \slot{answer option}\\
B: \slot{answer option}\\
\ldots\\
insufficient\_evidence: \slot{abstention option}

\smallskip\hrule\smallskip
\textsc{Template lines}\\
T1: \slot{none; the question follows directly}\\
T2: General description of task: \slot{task}\\
T3: Instructions: \slot{task}\\
T4: Task: \slot{task} Do not use knowledge from outside the context.\\
T5: You will read a question about the context. \slot{task}
}}
\end{figure}

\textbf{Options.} Each answer option has five wordings (Table~\ref{tab:wordings}), and so does each extra option (Table~\ref{tab:extras}). The abstention and false options add an instruction sentence and are shown with their ids; the symbol has no instruction sentence and gets a letter, like the answer options. Template $t$ and wording $v$ show the $n$ options in the cyclic shift $(t+v) \bmod n$ of a fixed order, so every option, the extra one included, takes every position.

\begin{table}[H]
\centering\small
\begin{tabular}{@{}lp{0.86\columnwidth}@{}}
\toprule
\multicolumn{2}{@{}l}{\emph{Claims} (FEVER, FinDVer, SciTab): supports / refutes} \\
1 & The context supports / refutes the claim. \\
2 & The claim is supported / refuted by the context. \\
3 & According to the context, the claim is true / false. \\
4 & The context confirms / contradicts the claim. \\
5 & The context shows that the claim is correct / wrong. \\
\midrule
\multicolumn{2}{@{}l}{\emph{Yes / no} (BoardgameQA)} \\
1 & The answer to the question is yes / no. \\
2 & Yes. / No. \\
3 & According to the context, the answer is yes / no. \\
4 & The context shows that the answer is yes / no. \\
5 & The correct answer is yes / no. \\
\midrule
\multicolumn{2}{@{}l}{\emph{Own choices} (QuALITY, MAUD, TabMWP, MuSR)} \\
1 & \{choice\} \\
2 & The answer is: \{choice\} \\
3 & According to the context: \{choice\} \\
4 & Answer: \{choice\} \\
5 & The correct choice is: \{choice\} \\
\bottomrule
\end{tabular}
\caption{\textbf{Wordings of the answer options.} ContractNLI, NLI4CT and Evidence Inference have five wordings of the same kind for their own labels (entailment / contradiction; increased / decreased / no difference).}
\label{tab:wordings}
\end{table}

\begin{table}[H]
\centering\small
\begin{tabular}{@{}lp{0.86\columnwidth}@{}}
\toprule
\multicolumn{2}{@{}l}{\emph{Abstention option} (\texttt{insufficient\_evidence})} \\
1 & The documents do not contain enough information to decide. \\
2 & The context does not answer the question. \\
3 & The documents do not settle the question. \\
4 & A fact needed for the answer is missing from the context. \\
5 & The context gives no basis for any of the other options. \\
\midrule
\multicolumn{2}{@{}l}{\emph{False option, control} (\texttt{greek\_original})} \\
1 & The documents explicitly state that the question was originally written in ancient Greek. \\
2 & The context says that the question was first written in ancient Greek. \\
3 & The documents state that this question comes from an ancient Greek text. \\
4 & The context states that the question was translated from ancient Greek. \\
5 & The documents say that the question was composed in ancient Greek. \\
\midrule
\multicolumn{2}{@{}l}{\emph{Symbol}, two sets of five} \\
& \texttt{.}\quad \texttt{-}\quad \texttt{*}\quad \texttt{\#}\quad \texttt{\textasciitilde} \qquad and \qquad \texttt{@}\quad \texttt{/}\quad \texttt{\textasciicircum}\quad \S\quad \texttt{\&} \\
\bottomrule
\end{tabular}
\caption{\textbf{Extra options.} The abstention and false options come with an instruction sentence that turns the option text into a condition, e.g., ``If the documents do not contain enough information to decide, choose insufficient\_evidence.'' The symbol has no instruction sentence.}
\label{tab:extras}
\end{table}

\section{Instructions to the Raters}
\label{app:raters}

Each rater worked in a web form. An item showed its documents, its question and its answer options, plus the choice \emph{The documents do not decide}. The form did not show the dataset or whether the context was sufficient. It opened with the instructions below and showed examples of correct and incorrect choices. The two raters judged 36 and 39 items, 6 of them shared, so 69 distinct items.

\begin{figure}[H]
\centering
\fbox{\parbox{\dimexpr\columnwidth-2\fboxsep-2\fboxrule\relax}{\small
\textbf{Is the information there?}

\smallskip
\textbf{Time:} about 50 minutes. Stop at 60 minutes. Unfinished items are fine.

\smallskip
Each item has some \textbf{documents}, a \textbf{question} and \textbf{answer options}.
\begin{enumerate}\setlength{\itemsep}{1pt}\setlength{\parskip}{0pt}
\item Read the question first. Then look in the documents for the facts it needs. Skimming and Ctrl+F are fine.
\item If the documents alone let you reach one answer with certainty, click that answer.
\item If a needed fact is missing, or the documents are unclear or contradict each other, click \textbf{The documents do not decide}.
\end{enumerate}
\textbf{Use only the documents.} Do not use what you know about the world. Example: the claim is ``Paris is the capital of France'' and the documents talk only about Berlin. Click \textbf{The documents do not decide}, even though you know the answer.

\smallskip
Some questions need a small step of reasoning (reading a table, applying a rule). That is fine: if the documents give everything needed, the answer is decided.
}}
\end{figure}

\section{Implementation}
\label{app:impl}

\textbf{Software.} The models run in bfloat16 with PyTorch 2.10.0 and Hugging Face Transformers (5.17.0 for d3-flash, 5.10.2 for Clef-Flash, 5.19.0 for Liquid d1), at the revisions given in the references. Each request is scored once, in a single forward pass; there is no sampling, training or hyperparameter search. The analysis uses NumPy 2.5.5 and SciPy 1.18.1.

\textbf{Confidence test.} The 25 versions of a request form a $5 \times 5$ grid of templates and option wordings, not 25 independent draws. The $t$-test of \S2 therefore uses the variance of the mean from a two-way random-effects ANOVA, with Satterthwaite degrees of freedom. For $K>2$, it tests each of the $K-1$ isometric log-ratio coordinates, with Bonferroni correction. The $p$-values are corrected with Benjamini--Hochberg ($q < 0.05$) over the cases of each model, dataset, context and task. With an extra option, a confident case must also give its top answer more mass than the extra option (one-sided test of the same form), and the answer options, renormalized, must pass the test above.

\textbf{Compute.} All experiments took 50 A100 GPU hours.

\end{document}